%% file: main_camera_ready.tex
\documentclass{article}

\usepackage[final]{corl_2026} 

\usepackage{xcolor}
\usepackage{graphicx}
\usepackage{amsmath}
\usepackage{amsfonts}
\usepackage{booktabs}
\usepackage{array}
\usepackage{makecell}
\usepackage{colortbl}
\usepackage{multirow}
\usepackage{caption}
\usepackage{wrapfig}

\definecolor{mydarkblue}{rgb}{0,0.08,0.45}
\definecolor{darkred}{rgb}{0.55,0,0}
\definecolor{light_green}{HTML}{E3F2D9}
\definecolor{deep_green}{HTML}{C8E5B3}
\definecolor{light_orange}{HTML}{fae5d3}
\definecolor{mid_orange}{HTML}{F5BEA5}
\definecolor{deep_orange}{HTML}{E77A61}

\definecolor{color1}{HTML}{B0C4DE}       
\definecolor{color1_light}{HTML}{E2E8F0} 

\definecolor{color2}{HTML}{D2C2C0}      
\definecolor{color2_light}{HTML}{ECE2E1}
\usepackage{hyperref}
\hypersetup{
    colorlinks=true,
    citecolor=mydarkblue, 
    linkcolor=darkred,    
    urlcolor=mydarkblue
}

\usepackage{algorithm}
\usepackage{algpseudocode}
\usepackage{amssymb}

\title{Cosmos as a Few-Shot Robot Learner}

\author{Zhuoyang Chen$^{1,2*}$ \quad Jiahang Cao$^{1*}$ \quad Hanzhong Guo$^{1}$ \\
\textbf{Qihao Zheng$^{3}$ \quad Chunfeng Song$^{3}$ \quad Ping Luo$^{1}$ \quad Andrew F. Luo$^{1\dagger}$} \\ 
$^1$HKU \quad $^2$UPenn \quad $^3$Shanghai AI Lab\\
\small{$^*$Equal contribution ~ $^\dagger$Corresponding author}
}

\begin{document}
\maketitle


\input{Sections/00_abstract}
\input{Sections/01_introduction}
\input{Sections/02_method}
\input{Sections/03_experiments}

\input{Sections/04_conclusion}

\bibliography{ref}  
\newpage
\input{Sections/05_appendix}

\end{document}

%% file: Sections/00_abstract.tex
\begin{abstract}
Pretrained world models offer a potential foundation for data-efficient robot learning, yet the best way to extract useful representations for control is unclear. We investigate Cosmos3-Nano-16B as a few-shot robot learner, freezing its weights and training only a lightweight behavior-cloning head. We evaluate ten tasks across MetaWorld, Franka Kitchen, and Adroit with 5, 10, or 25 demonstrations per task. Control performance depends strongly on readout location, denoising stage, and robot-state conditioning. Understanding features from middle layers outperform final-layer features on MetaWorld and Kitchen; generation features extracted early in denoising outperform later readouts across all benchmarks in the stateless setting. State conditioning further improves MetaWorld performance, with benefits varying across benchmarks. Selected readouts are competitive with R3M at five demonstrations but lag at larger budgets. These findings motivate a broader goal for world models (in Fig.~\ref{fig:teaser}): learning generalizable world representations that serve as a reusable foundation for rapid adaptation across tasks and environments. Our code and experimental results are publicly available at \url{https://github.com/janChen0310/cosmos_few_shot}.
\end{abstract}
\input{Fig_Tab_tex/teaser}

%% file: Fig_Tab_tex/teaser.tex
\begin{figure*}[h]
    \centering
    \vspace{-3mm}
    \includegraphics[width=\textwidth]{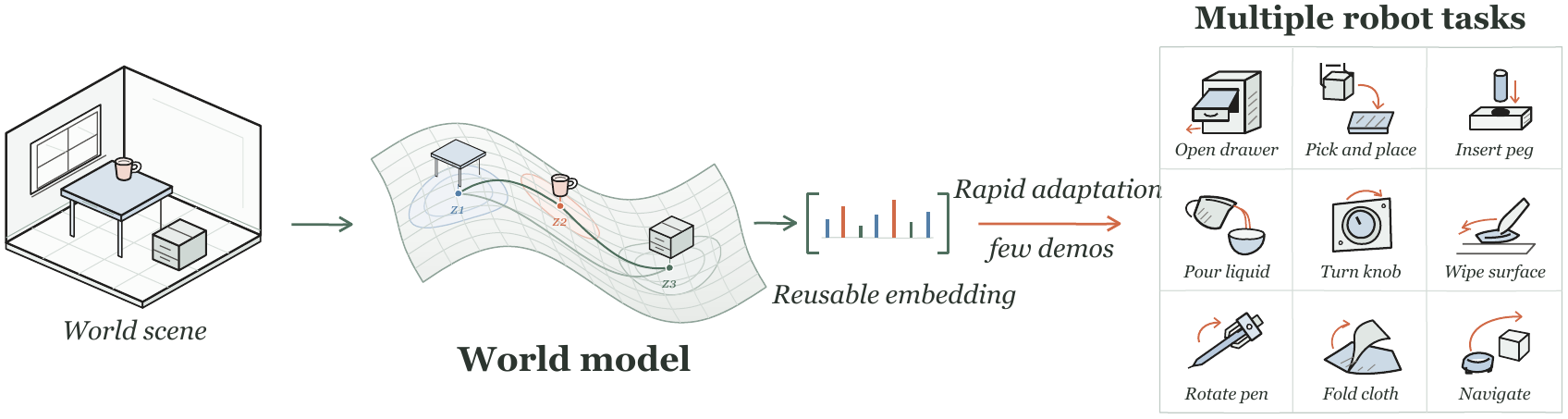}
    \caption{\textbf{Conceptual illustration.}
 Reusable scene embeddings from a world model could help robots adapt quickly to new tasks and environments with only a few demonstrations.
}
    \label{fig:teaser}
\end{figure*}

%% file: Sections/01_introduction.tex
\section{Introduction}
Generalization and adaptation remain central problems in robot learning. A common strategy is to expand the scale and diversity of robot datasets to cover more tasks, environments, and embodiments \cite{o2024open,intelligence2025pi05}. Yet collecting high-quality demonstrations at this scale is costly. World models~\cite{ha2018world,assran2025v,seedance2026seedance,intelligence2026pi} offer a promising foundation for few-shot learning: their pretrained representations may encode knowledge of scenes, interactions, and motion that can be reused across tasks. We therefore ask whether this knowledge can be accessed through frozen representations to learn effective robot policies from only a few demonstrations.

Extracting an embedding is a research problem: where and when a generative model is read changes its value for control. SCR~\cite{gupta2024pre} trains control policies on features of a frozen Stable Diffusion model. Video-model policies such as VPP~\cite{hu2024video}, mimic-video~\cite{pai2025mimic}, and Cosmos Policy~\cite{kim2026cosmos} instead adapt a video generator to robot data and learn actions with large networks. Yet they all train the models from 25 or more demonstrations per task.

In this work, we study Cosmos3-Nano~\cite{agarwal2026cosmos} as a few-shot robot learner through its frozen representations with limited demonstrations. Our analysis asks where to extract features, when to read them during denoising, and how proprioceptive conditioning affects performance. We freeze pretrained weights and train only a lightweight action head using 5, 10, or 25 demonstrations per task. We evaluate closed-loop control on 10 tasks across MetaWorld~\cite{yu2020meta}, Franka Kitchen~\cite{gupta2019relay}, and Adroit~\cite{rajeswaran2017learning}.

Our results show that extraction choices substantially affect control performance. Early-denoising features outperform late-denoising features across all three benchmarks, while conditioning the frozen model on robot state improves MetaWorld performance with task-dependent benefits elsewhere. Selected Cosmos readouts achieve five-demonstration success rates close to R3M when averaged across benchmarks. These findings establish practical utility alongside important limitations. \textbf{As world models advance, our aim is to inform how their learned representations can become a foundation for fast, data-efficient adaptation to downstream robot tasks.}

%% file: Sections/02_method.tex
\section{Method}
\input{Fig_Tab_tex/tab_all_results}
\noindent\textbf{From representations to actions.}
We extract hidden states from frozen Cosmos3-Nano \cite{agarwal2026cosmos}, mean-pool over selected token positions \(\mathcal R\), and concatenate selected layers \(\mathcal L\). The resulting representation is combined with two-step proprioceptive history $q_{t-1},q_t$ and passed to a 2-layer MLP \(g_\theta\):
\[
\begin{aligned}
f_t = \operatorname{concat}_{\ell\in\mathcal L}
\left(\frac{1}{|\mathcal R|}\sum_{r\in\mathcal R}h_{t,r}^{(\ell)}\right), \quad{\tilde A}_t = g_\theta([f_t;q_{t-1};q_t]).
\end{aligned}
\]
Only \(g_\theta\) is trained. Its output is a normalized action chunk, which is rescaled to environment action units for execution. We investigate two sources of representations.

\noindent\textbf{Reasoner mode: Cosmos as a VLM.}
We run the visual encoder and understanding tower, reading hidden states at image-token positions. We denote the final normalized readout by \texttt{cosmos\_vlm}, and examine intermediate layers 8, 17, 26, and the final layer (for example, layer~8 is denoted by \texttt{cosmos\_vlm\_l08}). We also concatenate all four readouts as \texttt{cosmos\_vlm\_concat}. Layer indices are zero-based; intermediate readouts precede final normalization. Because image tokens precede the instruction under causal attention, these features do not incorporate the subsequent task text.

\noindent\textbf{Policy mode: Cosmos as a policy.}
We condition the generation tower on the current image, the task instruction, and the current \& prior robot states, initializing future-frame and action slots with fixed Gaussian noise. We read either current-frame tokens or action tokens, yielding \texttt{cosmos\_policy\_vision} and \texttt{cosmos\_policy\_action} features, respectively. Both concatenate mean-pooled features from layers 8, 17, 26, and the final normalized output.

We investigate denoising stage by comparing action-token readouts at the first and thirtieth evaluations of the official sampler on its stateless input, corresponding to noise levels approximately 1 and 0.256. 
Table \ref{tab:fewshot}'s policy rows use one forward pass at noise level 1, with the two state rows linearly transformed, zero-padded, and embedded by the pretrained DROID action embedding.
For both token types, matched variants omit these rows while preserving action noise. Proprioception remains available to the MLP in every variant. The denoising comparison uses the official ten-channel noise configuration; the conditioning comparison uses all 64 action channels.

\section{Experimental Setup}

\noindent\textbf{Policy learning.}
We follow R3M-style behavior cloning~\cite{nair2022r3m}: $g_\theta$ (BatchNorm, two 256-unit tanh hidden layers) is trained with MSE on channel-standardized 16-step action chunks using Adam ($10^{-3}$), batch size 32, and 20,000 updates, and executes eight steps before replanning. All models share the actor and training protocol, only the representation differs.

\noindent\textbf{Baselines and benchmarks.}
We compare against R3M~\cite{nair2022r3m}, ImageNet-pretrained ResNet-50~\cite{he2016deep}, DINOv2~\cite{oquab2023dinov2}, DINOv3~\cite{simeoni2025dinov3}, TIPSv2~\cite{cao2026tipsv2}, and a proprioception-only baseline. Evaluation covers five MetaWorld tasks, three Franka Kitchen tasks, and two Adroit tasks, using 5, 10, or 25 demonstrations per task. Demonstration subsets are matched across methods and nested across budgets for each of three data seeds. Each policy is evaluated on 50 episodes using two evaluation seeds. We report success rates with sample standard deviations across data seeds, averaging evaluation seeds within each policy.

%% file: Fig_Tab_tex/tab_all_results.tex

\definecolor{1st}{HTML}{D2C2C0}       
\definecolor{2nd}{HTML}{ECE2E1} 
\definecolor{cap_1st}{HTML}{7D5C58}       
\definecolor{cap_2nd}{HTML}{B29692}       



\newcommand{\fsScore}[2]{%
  #1{\fontsize{5.8}{6.4}\selectfont\,\textpm\,#2}}
\newcommand{\fsFirst}[2]{%
  \cellcolor{1st}\fsScore{#1}{#2}}
\newcommand{\fsSecond}[2]{%
  \cellcolor{2nd}\fsScore{#1}{#2}}
\newcommand{\fsMethod}[1]{%
  {\fontsize{7.5}{8.5}\selectfont\texttt{#1}}}

\begin{table*}[t]
  \centering
    \caption{\textbf{Few-shot policy performance.}
Closed-loop success (\%) with 5/10/25 demonstrations per task, mean $\pm$ s.d. over three data seeds;
\textcolor{cap_1st}{\textbf{1st}} and \textcolor{cap_2nd}{\textbf{2nd}}
mark the top two results per column.
}
  \label{tab:fewshot}

  \begingroup
  \small
  \setlength{\tabcolsep}{2pt}
  \renewcommand{\arraystretch}{1.18}

  \resizebox{\textwidth}{!}{%
  \begin{tabular}{@{}l*{12}{c}@{}}
    \toprule
    & \multicolumn{4}{c}{\textbf{MetaWorld}}
    & \multicolumn{4}{c}{\textbf{Franka Kitchen}}
    & \multicolumn{4}{c}{\textbf{Adroit}} \\
    \cmidrule(lr){2-5}
    \cmidrule(lr){6-9}
    \cmidrule(lr){10-13}
    Representation
      & 5 & 10 & 25 & Avg
      & 5 & 10 & 25 & Avg
      & 5 & 10 & 25 & Avg \\
    \midrule

    R3M
      & \fsScore{54.5}{6.6} & \fsSecond{68.1}{6.3}
      & \fsFirst{70.3}{2.9} & \fsSecond{64.3}{4.7}
      & \fsScore{73.6}{23.1} & \fsFirst{89.6}{18.1}
      & \fsScore{80.9}{11.4} & \fsFirst{81.3}{12.4}
      & \fsScore{14.7}{2.1} & \fsFirst{24.3}{6.0}
      & \fsFirst{28.7}{3.5} & \fsFirst{22.6}{3.8} \\

    TIPSv2
      & \fsScore{43.3}{7.4} & \fsScore{59.5}{2.3}
      & \fsSecond{68.9}{7.3} & \fsScore{57.2}{3.9}
      & \fsSecond{77.3}{15.0} & \fsScore{75.6}{18.7}
      & \fsScore{80.4}{12.8} & \fsScore{77.8}{14.5}
      & \fsScore{16.0}{1.7} & \fsScore{19.0}{3.6}
      & \fsScore{20.3}{2.9} & \fsScore{18.4}{1.2} \\

    ResNet-50
      & \fsScore{47.2}{2.2} & \fsScore{60.0}{4.5}
      & \fsScore{64.8}{7.7} & \fsScore{57.3}{3.3}
      & \fsScore{65.1}{15.6} & \fsScore{63.1}{11.9}
      & \fsScore{78.7}{8.0} & \fsScore{69.0}{2.8}
      & \fsScore{14.0}{3.0} & \fsScore{12.0}{1.0}
      & \fsScore{18.7}{2.3} & \fsScore{14.9}{0.2} \\

    DINOv2
      & \fsScore{46.9}{1.9} & \fsScore{50.5}{7.8}
      & \fsScore{64.9}{6.5} & \fsScore{54.1}{3.9}
      & \fsScore{68.2}{4.5} & \fsScore{75.6}{7.1}
      & \fsScore{79.6}{8.4} & \fsScore{74.4}{6.0}
      & \fsScore{14.3}{3.8} & \fsScore{12.0}{4.4}
      & \fsScore{21.3}{5.8} & \fsScore{15.9}{3.9} \\

    DINOv3
      & \fsScore{40.1}{1.6} & \fsScore{50.4}{7.5}
      & \fsScore{62.1}{3.7} & \fsScore{50.9}{2.4}
      & \fsScore{72.9}{3.0} & \fsScore{72.9}{6.4}
      & \fsScore{83.3}{6.6} & \fsScore{76.4}{3.2}
      & \fsSecond{16.0}{1.0} & \fsScore{18.3}{3.8}
      & \fsScore{20.7}{5.1} & \fsScore{18.3}{2.1} \\

    Proprio. only
      & \fsScore{31.2}{3.8} & \fsScore{36.3}{2.8}
      & \fsScore{32.7}{3.4} & \fsScore{33.4}{2.6}
      & \fsScore{47.1}{7.7} & \fsScore{54.4}{19.6}
      & \fsScore{46.7}{6.4} & \fsScore{49.4}{10.7}
      & \fsScore{7.3}{2.5} & \fsScore{6.7}{2.5}
      & \fsScore{7.3}{0.6} & \fsScore{7.1}{1.5} \\

    \midrule

    \texttt{cosmos\_vlm\_l08}
      & \fsScore{42.9}{2.4} & \fsScore{52.4}{3.8}
      & \fsScore{62.8}{6.7} & \fsScore{52.7}{4.2}
      & \fsFirst{80.0}{7.7} & \fsScore{71.6}{15.6}
      & \fsSecond{84.9}{6.7} & \fsScore{78.8}{5.1}
      & \fsFirst{19.0}{1.7} & \fsSecond{20.7}{2.9}
      & \fsSecond{27.3}{4.2} & \fsSecond{22.3}{0.6} \\

    \texttt{cosmos\_vlm\_concat}
      & \fsScore{37.7}{4.6} & \fsScore{46.5}{3.4}
      & \fsScore{51.9}{10.4} & \fsScore{45.4}{4.4}
      & \fsScore{61.1}{10.8} & \fsScore{68.9}{15.4}
      & \fsScore{80.9}{5.6} & \fsScore{70.3}{8.3}
      & \fsScore{16.0}{4.4} & \fsScore{19.0}{2.6}
      & \fsScore{22.0}{2.6} & \fsScore{19.0}{1.5} \\


    \texttt{cosmos\_policy\_vision}
      & \fsSecond{57.2}{8.0} & \fsScore{66.3}{6.7}
      & \fsScore{68.4}{2.8} & \fsScore{64.0}{5.8}
      & \fsScore{71.1}{7.8} & \fsSecond{80.0}{17.9}
      & \fsFirst{89.8}{6.2} & \fsSecond{80.3}{5.5}
      & \fsScore{15.7}{3.5} & \fsScore{19.7}{1.2}
      & \fsScore{19.7}{2.3} & \fsScore{18.3}{1.5} \\

    \texttt{cosmos\_policy\_action}
      & \fsFirst{62.9}{6.1} & \fsFirst{71.1}{8.1}
      & \fsScore{67.3}{1.2} & \fsFirst{67.1}{1.9}
      & \fsScore{66.0}{10.4} & \fsScore{77.1}{8.9}
      & \fsScore{71.6}{5.2} & \fsScore{71.6}{2.4}
      & \fsScore{14.0}{6.6} & \fsScore{20.0}{3.5}
      & \fsScore{24.0}{4.4} & \fsScore{19.3}{2.4} \\



    \bottomrule
  \end{tabular}%
  }
  \endgroup
\end{table*}

%% file: Sections/03_experiments.tex
\section{Experimental Results}

\subsection{Overall Results of Few-Shot Policy Learning}

Tab.~\ref{tab:fewshot} shows that frozen Cosmos representations support few-shot control with a lightweight MLP. With five demonstrations, \texttt{cosmos\_policy\_vision} and \texttt{cosmos\_policy\_action} achieve success rates of 48.0\% and 47.6\%, averaged equally across benchmarks, close to R3M's 47.6\%. Across demonstration budgets, action features attain the highest reported MetaWorld mean (67.1\%), while vision features approach R3M on Kitchen (80.3\% vs. 81.3\%). R3M has the highest Adroit mean (22.6\%). Layer-8 VLM features achieve higher means than multi-layer concatenation on all three benchmarks. 
Cosmos provides useful features for few-shot control, but their utility depends on the readout and conditioning. The computational cost and why Action features trail R3M with more demonstrations are discussed in Appendix \ref{app:computation_cost} \& \ref{app:budget}.                                

\subsection{Representation Extraction Matters}
\input{Fig_Tab_tex/fig_main}
\noindent\textbf{Reasoner readout.}
We mean-pool image-token hidden states from L8, L17, L26, or Final, and compare them with concatenation across these readouts (Fig.~\ref{fig:extraction}a). Image tokens precede the instruction and cannot attend to it. L8 has the highest reported mean on all three benchmarks, exceeding Final by 10.8 and 10.5 percentage points on MetaWorld and Kitchen. Higher layers and concatenation do not automatically yield better control features; smaller differences across evaluation batches remain inconclusive.

\noindent\textbf{Denoising stage.}
In policy mode, we pool current-frame tokens (Vision) or action tokens (Action). To isolate denoising stage, we read Action features at evaluations 1 and 30 of the same official stateless sampler (Fig.~\ref{fig:extraction}b). Early features yield higher means on all benchmarks, with gains of 35.0, 24.4, and 9.0 points on MetaWorld, Kitchen, and Adroit. Progress along the sampler therefore does not guarantee a better frozen representation for control.

\noindent\textbf{State conditioning.}
A matched evaluation isolates state conditioning inside frozen Cosmos; every MLP still receives proprioception (Fig.~\ref{fig:extraction}c). On MetaWorld, adding state improves Action and Vision features by 12.1 and 6.0 points, respectively. Effects on Kitchen and Adroit are smaller and vary across readouts. Conditioning the frozen model can benefit control even when the action head already receives state, with benefits depending on the benchmark.

\input{Fig_Tab_tex/fig_analyses}

\newif\ifcosmosumap
\cosmosumaptrue

\subsection{What Do the Representations Encode?}

\ifcosmosumap
    \input{Fig_Tab_tex/fig_umap}
\fi

We fit ridge probes to simulator object and goal states, selecting regularization on validation demonstrations and evaluating on held-out demonstrations in five folds. Cosmos-V achieves benchmark-mean $R^2$ of 0.99, 0.90, and 0.94 on MetaWorld, Kitchen, and Adroit, close to R3M's 0.99, 0.89, and 0.96 (Fig.~\ref{fig:state_probe}a). Cosmos-A also retains readily decodable state, while VLM-Final yields 0.94, 0.80, and 0.89. Inputs and feature dimensions differ: policy features receive instructions and proprioception, whereas visual baselines receive images alone.

Single-layer probes reveal depth-dependent changes across denoising (Fig.~\ref{fig:state_probe}b, c). At Final, Action $R^2$ decreases from 0.91 to 0.85 between evaluations 1 and 30, compared with 0.92 to 0.90 for Vision. These state-conditioned probes complement the stateless controller ablation with a distinct measurement of state decodability. High state decodability alone does not guarantee effective few-shot control.

\ifcosmosumap
Kitchen UMAP projections illustrate task-dependent organization (Fig.~\ref{fig:kitchen_umap}). Policy features show task-dependent starting regions, while image-only baselines share starting regions, consistent with Cosmos's additional instruction and state inputs. Cluster separation is illustrative and does not establish better control or dynamics understanding.
\fi

%% file: Fig_Tab_tex/fig_main.tex
\begin{figure*}[t]
    \centering
    \includegraphics[width=\textwidth]{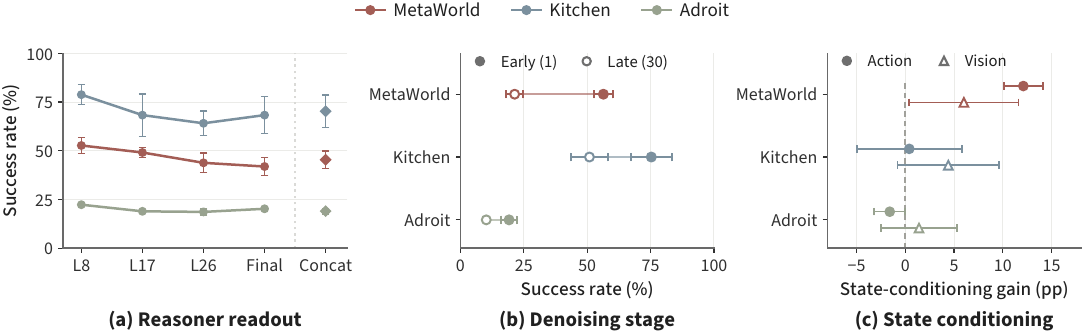}
    \caption{\textbf{Representation extraction ablations.}
(a) Reasoner readouts. 
(b) Action features at 1st and 30th denoising step. 
(c) State conditioning inside Cosmos; all MLPs receive proprioception.
Adding state embedding generally improves the performance.
}
    \label{fig:extraction}
\end{figure*}

%% file: Fig_Tab_tex/fig_analyses.tex
\begin{figure*}[!t]
    \centering
    \includegraphics[width=\textwidth]{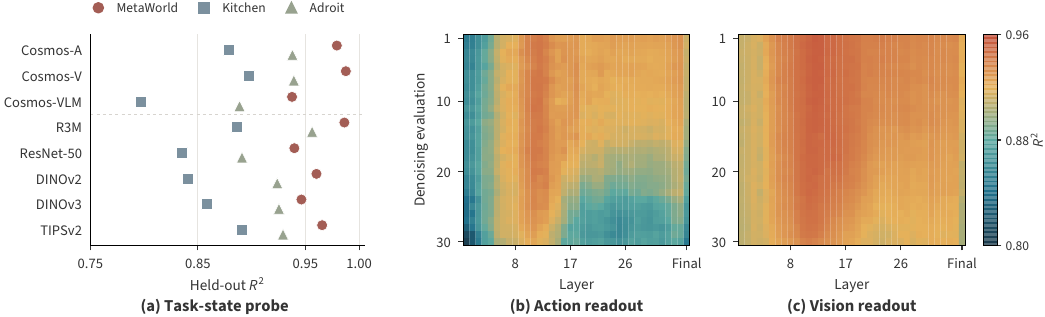}
    \caption{\textbf{State encoding across readouts.}
Ridge probes decode object/goal states with five folds split by demonstration.
(a) Benchmark-mean $R^2$: policy features score close to R3M.
(b) Action: late denoising reduces deep-layer decodability.
(c) Vision: high decodability persists throughout denoising.
(b,c) average ten tasks; 
Cosmos-A/V: state-conditioned \texttt{cosmos\_policy\_action/vision} (step 1);
Cosmos-VLM: final-layer \texttt{cosmos\_vlm}.}
    \label{fig:state_probe}
\end{figure*}

%% file: Fig_Tab_tex/fig_umap.tex
\begin{wrapfigure}{r}{0.48\columnwidth}
    \centering
    \includegraphics[width=\linewidth]{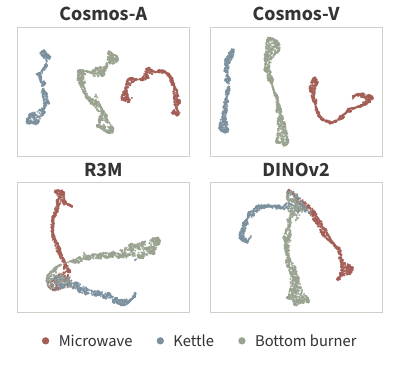}
    \caption{\textbf{Kitchen UMAP.}
    Colors denote tasks.
    Cosmos-A/V receive instructions, state, and images; baselines receive images.
    Independently fitted panels have incomparable distances.}
    \label{fig:kitchen_umap}
    \vspace{-3mm}
\end{wrapfigure}

%% file: Sections/04_conclusion.tex
\section{Conclusion}

Our study suggests evaluating world models by how readily their pretrained knowledge supports learning from limited demonstrations. This perspective motivates treating downstream adaptation as a model design objective alongside prediction and generation. As world models advance, reusable representations could help translate stronger pretraining into lower demonstration requirements for robot learning, enabling rapid adaptation to new complex tasks.

%% file: Sections/05_appendix.tex
\appendix
\section{Appendix}

\subsection{Computational Cost}
\label{app:computation_cost}
\input{Fig_Tab_tex/tab_latency}
\noindent\textbf{Measurement.}
We define inference latency as the wall-clock time of one policy query, from the current observation to the predicted 16-step action chunk, including both representation extraction and \(g_\theta\). Since eight steps are executed before replanning, one query serves eight control steps. We time every method with the closed-loop evaluation code on the MetaWorld hammer task, at batch size 1 on one NVIDIA A800-SXM4-40GB GPU (Cosmos3-Nano in bf16, the baselines in fp32), synchronizing the GPU before and after each timed call. Each run evaluates one episode (63 queries) in a separate process; we discard the first five queries as warm-up and average the remaining 58. Each method is measured in three independent runs, and Table~\ref{tab:latency} reports the mean and sample standard deviation over runs. Variants that differ only in the layers read or in the two state rows lie within 4.2\,ms of each other, so we merge each such family into one row and pool its runs.

\noindent\textbf{Results.}
Cosmos readouts are slower than the baselines mainly because Cosmos3-Nano is much larger: its 16B parameters are about 50 times those of DINOv2, DINOv3, and TIPSv2 (ViT-L, 0.3B) and 700 times those of R3M and ResNet-50 (24M). Reasoner mode runs only the visual encoder and understanding tower, about half of these parameters, and takes 74.5\,ms per query; policy mode takes 157--163\,ms, compared with at most 24.9\,ms for the baselines. Almost all of a Cosmos query is spent computing the representation, as pooling and the MLP take 1--5\,ms for every method. Policy-mode readouts nevertheless need only one network evaluation: in the stateless setting, early-denoising action features outperform late ones on all three benchmarks (Fig.~1b), so we read features from one forward pass at noise level 1. Full denoising, which runs all 30 steps of the official sampler, takes 2.80 s per query, about 18 times as long as \texttt{cosmos\_policy\_action}.

\subsection{Performance across Demonstration Budgets}
\label{app:budget}
\input{Fig_Tab_tex/tab_kbudget}
Table~\ref{tab:kbudget} breaks down why \texttt{cosmos\_policy\_action} trails R3M with more demonstrations. The gap opens mainly on MetaWorld, where its lead over R3M shrinks by 11 points and disappears by 25 demonstrations. Kitchen trails R3M by a similar margin at every budget, and Adroit's gap widens by 4 points. The MetaWorld lead comes from the state rows: without them, the readout stays within 2 points of the visual baselines' mean, while the gain from the state rows falls from 18.0 to 1.5 points. Since the MLP receives the same proprioception either way, we read the state rows as a prior that helps when demonstrations are few and matters less as they accumulate, a pattern also reported for pretrained image features~\cite{kornblith2019better}, visuomotor representations~\cite{hansen2022pre}, and video-model features~\cite{pai2025mimic}. Feature dimension alone does not explain the trend: without state rows, the same 16,384-dimensional Action readout gains 20.9 points from 5 to 25 demonstrations on MetaWorld, within the 15.7 to 25.6 of the visual baselines.

%% file: Fig_Tab_tex/tab_latency.tex
\begin{table}[ht]
  \providecommand{\fsScore}[2]{%
    #1{\fontsize{5.8}{6.4}\selectfont\,\textpm\,#2}}
  \centering
  \caption{\textbf{Inference latency.}
Wall-clock time (ms) of one policy query at batch size 1, mean $\pm$ s.d. over three independent runs.
Full denoising runs all 30 steps of the Cosmos3 sampler and reads action tokens at the last one (Late (30) in Fig. \ref{fig:extraction}b).
}
  \label{tab:latency}

  \begingroup
  \small
  \setlength{\tabcolsep}{6pt}
  \renewcommand{\arraystretch}{1.18}

  \begin{tabular}{@{}lr@{}}
    \toprule
    Representation & Latency (ms) \\
    \midrule
    R3M & \fsScore{6.4}{0.1} \\
    TIPSv2 & \fsScore{23.7}{0.1} \\
    ResNet-50 & \fsScore{7.3}{0.1} \\
    DINOv2 & \fsScore{24.9}{0.1} \\
    DINOv3 & \fsScore{23.1}{0.1} \\
    Proprio. only & \fsScore{1.2}{0.0} \\
    \midrule
    \texttt{cosmos\_vlm} & \fsScore{74.5}{1.6} \\
    \texttt{cosmos\_policy\_vision} & \fsScore{162.5}{1.9} \\
    \texttt{cosmos\_policy\_action} & \fsScore{157.2}{1.1} \\
    \midrule
    Full denoising (30 steps) & \fsScore{2801.3}{7.6} \\
    \bottomrule
  \end{tabular}
  \endgroup
\end{table}

%% file: Fig_Tab_tex/tab_kbudget.tex
\begin{table}[ht]
  \centering
  \caption{\textbf{Why \texttt{cosmos\_policy\_action} trails R3M with more demonstrations.}
Differences in success rate (percentage points) at 5/10/25 demonstrations, mean $\pm$ s.d. over three data seeds as in Table~\ref{tab:fewshot}. Top: \texttt{cosmos\_policy\_action} minus R3M, per benchmark and averaged over the three. Bottom (MetaWorld only): \texttt{cosmos\_policy\_action} and the same readout without state rows, each minus the mean of the five visual baselines; the gain from the state rows is their difference, computed per data seed before rounding.}
  \label{tab:kbudget}
  \begingroup
  \small
  \setlength{\tabcolsep}{6pt}
  \renewcommand{\arraystretch}{1.18}
  \newcommand{\kb}[2]{$#1${\scriptsize\,$\pm$\,#2}}

  \begin{tabular}{@{}lccc@{}}
    \toprule
     & 5 & 10 & 25 \\
    \midrule
    \multicolumn{4}{@{}l}{\emph{Gap to R3M}} \\
    Mean over benchmarks & \kb{+0.1}{6.4} & \kb{-4.6}{5.5} & \kb{-5.6}{6.0} \\
    MetaWorld & \kb{+8.4}{12.3} & \kb{+2.9}{13.5} & \kb{-2.9}{2.4} \\
    Kitchen & \kb{-7.6}{13.1} & \kb{-12.4}{25.4} & \kb{-9.3}{15.3} \\
    Adroit & \kb{-0.7}{5.0} & \kb{-4.3}{9.1} & \kb{-4.7}{2.1} \\
    \midrule
    \multicolumn{4}{@{}l}{\emph{MetaWorld, gap to the mean of the five visual baselines}} \\
    \texttt{cosmos\_policy\_action} & \kb{+16.5}{9.0} & \kb{+13.4}{6.4} & \kb{+1.1}{4.0} \\
    Same readout without state rows & \kb{-1.5}{5.2} & \kb{-2.0}{4.4} & \kb{-0.3}{9.6} \\
    Gain from the state rows & \kb{+18.0}{5.4} & \kb{+15.3}{7.7} & \kb{+1.5}{12.0} \\
    \bottomrule
  \end{tabular}
  \endgroup
\end{table}

%% file: ref.bib
@article{nair2022r3m,
  title={R3m: A universal visual representation for robot manipulation},
  author={Nair, Suraj and Rajeswaran, Aravind and Kumar, Vikash and Finn, Chelsea and Gupta, Abhinav},
  journal={arXiv preprint arXiv:2203.12601},
  year={2022}
}

@article{agarwal2026cosmos,
  title={Cosmos 3: Omnimodal world models for physical ai},
  author={Agarwal, Niket and Ali, Arslan and Allen, Jon and Antolini, Martin and Aubame, Adeline and Azzolini, Alisson and Bai, Junjie and Bala, Maciej and Balaji, Yogesh and Bapst, Josh and others},
  journal={arXiv preprint arXiv:2606.02800},
  year={2026}
}

@inproceedings{o2024open,
  title={Open x-embodiment: Robotic learning datasets and rt-x models: Open x-embodiment collaboration 0},
  author={O’Neill, Abby and Rehman, Abdul and Maddukuri, Abhiram and Gupta, Abhishek and Padalkar, Abhishek and Lee, Abraham and Pooley, Acorn and Gupta, Agrim and Mandlekar, Ajay and Jain, Ajinkya and others},
  booktitle={IEEE International Conference on Robotics and Automation (ICRA)},
  pages={6892--6903},
  year={2024},
  organization={IEEE}
}

@article{intelligence2025pi05,
  title={$\pi_{0.5}$: a Vision-Language-Action Model with Open-World Generalization},
  author={Intelligence, Physical and Black, Kevin and Brown, Noah and Darpinian, James and Dhabalia, Karan and Driess, Danny and Esmail, Adnan and Equi, Michael and Finn, Chelsea and Fusai, Niccolo and others},
  journal={arXiv preprint arXiv:2504.16054},
  year={2025}
}

@inproceedings{he2016deep,
  title={Deep residual learning for image recognition},
  author={He, Kaiming and Zhang, Xiangyu and Ren, Shaoqing and Sun, Jian},
  booktitle={IEEE Conference on Computer Vision and Pattern Recognition (CVPR)},
  pages={770--778},
  year={2016}
}

@article{oquab2023dinov2,
  title={Dinov2: Learning robust visual features without supervision},
  author={Oquab, Maxime and Darcet, Timoth{\'e}e and Moutakanni, Th{\'e}o and Vo, Huy and Szafraniec, Marc and Khalidov, Vasil and Fernandez, Pierre and Haziza, Daniel and Massa, Francisco and El-Nouby, Alaaeldin and others},
  journal={arXiv preprint arXiv:2304.07193},
  year={2023}
}

@article{simeoni2025dinov3,
  title={Dinov3},
  author={Sim{\'e}oni, Oriane and Vo, Huy V and Seitzer, Maximilian and Baldassarre, Federico and Oquab, Maxime and Jose, Cijo and Khalidov, Vasil and Szafraniec, Marc and Yi, Seungeun and Ramamonjisoa, Micha{\"e}l and others},
  journal={arXiv preprint arXiv:2508.10104},
  year={2025}
}

@article{cao2026tipsv2,
  title={Tipsv2: Advancing vision-language pretraining with enhanced patch-text alignment},
  author={Cao, Bingyi and Chen, Koert and Maninis, Kevis-Kokitsi and Chen, Kaifeng and Karpur, Arjun and Xia, Ye and Dua, Sahil and Dabral, Tanmaya and Han, Guangxing and Han, Bohyung and others},
  journal={arXiv preprint arXiv:2604.12012},
  year={2026}
}

@inproceedings{yu2020meta,
  title={Meta-world: A benchmark and evaluation for multi-task and meta reinforcement learning},
  author={Yu, Tianhe and Quillen, Deirdre and He, Zhanpeng and Julian, Ryan and Hausman, Karol and Finn, Chelsea and Levine, Sergey},
  booktitle={Conference on Robot Learning (CoRL)},
  pages={1094--1100},
  year={2020},
  organization={PMLR}
}

@article{gupta2019relay,
  title={Relay policy learning: Solving long-horizon tasks via imitation and reinforcement learning},
  author={Gupta, Abhishek and Kumar, Vikash and Lynch, Corey and Levine, Sergey and Hausman, Karol},
  journal={arXiv preprint arXiv:1910.11956},
  year={2019}
}

@article{rajeswaran2017learning,
  title={Learning complex dexterous manipulation with deep reinforcement learning and demonstrations},
  author={Rajeswaran, Aravind and Kumar, Vikash and Gupta, Abhishek and Vezzani, Giulia and Schulman, John and Todorov, Emanuel and Levine, Sergey},
  journal={arXiv preprint arXiv:1709.10087},
  year={2017}
}

@article{seedance2026seedance,
  title={Seedance 2.0: Advancing video generation for world complexity},
  author={Seedance, Team and Chen, De and Chen, Liyang and Chen, Xin and Chen, Ying and Chen, Zhuo and Chen, Zhuowei and Cheng, Feng and Cheng, Tianheng and Cheng, Yufeng and others},
  journal={arXiv preprint arXiv:2604.14148},
  year={2026}
}

@article{intelligence2026pi,
  title={$\pi_{0.7}$: a Steerable Generalist Robotic Foundation Model with Emergent Capabilities},
  author={Intelligence, Physical and Ai, Bo and Amin, Ali and Aniceto, Raichelle and Balakrishna, Ashwin and Balke, Greg and Black, Kevin and Bokinsky, George and Cao, Shihao and Charbonnier, Thomas and others},
  journal={arXiv preprint arXiv:2604.15483},
  year={2026}
}

@article{ha2018world,
  title={World models},
  author={Ha, David and Schmidhuber, J{\"u}rgen},
  journal={arXiv preprint arXiv:1803.10122},
  volume={2},
  number={3},
  pages={440},
  year={2018}
}

@article{assran2025v,
  title={V-jepa 2: Self-supervised video models enable understanding, prediction and planning},
  author={Assran, Mido and Bardes, Adrien and Fan, David and Garrido, Quentin and Howes, Russell and Muckley, Matthew and Rizvi, Ammar and Roberts, Claire and Sinha, Koustuv and Zholus, Artem and others},
  journal={arXiv preprint arXiv:2506.09985},
  year={2025}
}

@article{gupta2024pre,
  title={Pre-trained text-to-image diffusion models are versatile representation learners for control},
  author={Gupta, Gunshi and Yadav, Karmesh and Gal, Yarin and Kira, Zsolt and Batra, Dhruv and Lu, Cong and Rudner, Tim G},
  journal={Advances in Neural Information Processing Systems (NeurIPS)},
  volume={37},
  pages={74182--74210},
  year={2024}
}

@article{hu2024video,
  title={Video prediction policy: A generalist robot policy with predictive visual representations},
  author={Hu, Yucheng and Guo, Yanjiang and Wang, Pengchao and Chen, Xiaoyu and Wang, Yen-Jen and Zhang, Jianke and Sreenath, Koushil and Lu, Chaochao and Chen, Jianyu},
  journal={arXiv preprint arXiv:2412.14803},
  year={2024}
}

@article{pai2025mimic,
  title={mimic-video: Video-action models for generalizable robot control beyond vlas},
  author={Pai, Jonas and Achenbach, Liam and Montesinos, Victoriano and Forrai, Benedek and Mees, Oier and Nava, Elvis},
  journal={arXiv preprint arXiv:2512.15692},
  year={2025}
}

@article{kim2026cosmos,
  title={Cosmos policy: Fine-tuning video models for visuomotor control and planning},
  author={Kim, Moo Jin and Gao, Yihuai and Lin, Tsung-Yi and Lin, Yen-Chen and Ge, Yunhao and Lam, Grace and Liang, Percy and Song, Shuran and Liu, Ming-Yu and Finn, Chelsea and others},
  journal={arXiv preprint arXiv:2601.16163},
  year={2026}
}

@inproceedings{kornblith2019better,
  title={Do better imagenet models transfer better?},
  author={Kornblith, Simon and Shlens, Jonathon and Le, Quoc V},
  booktitle={IEEE/CVF Conference on Computer Vision and Pattern Recognition (CVPR)},
  pages={2661--2671},
  year={2019}
}

@article{hansen2022pre,
  title={On pre-training for visuo-motor control: Revisiting a learning-from-scratch baseline},
  author={Hansen, Nicklas and Yuan, Zhecheng and Ze, Yanjie and Mu, Tongzhou and Rajeswaran, Aravind and Su, Hao and Xu, Huazhe and Wang, Xiaolong},
  journal={arXiv preprint arXiv:2212.05749},
  year={2022}
}
